\documentclass[runningheads]{llncs}
\usepackage[T1]{fontenc} 
\usepackage[utf8]{inputenc}
\usepackage{lmodern}
\usepackage{microtype}
\usepackage{amsmath,amssymb,amsfonts,mathtools}
\newif\ifshowappendix
\showappendixfalse 
\usepackage{tikz}
\usetikzlibrary{decorations.pathreplacing}
\usepackage{pgfplots}
\usepgfplotslibrary{groupplots}
\pgfplotsset{compat=1.18}

\usepackage{booktabs}
\usepackage{array}
\usepackage{subcaption}
\usepackage[inline]{enumitem}
\usepackage{algorithm}
\usepackage{booktabs}
\usepackage{algpseudocode}
\usepackage{hyperref}
\usepackage[nameinlink,capitalise]{cleveref}
\makeatletter
\def\theHALG@line{\thealgorithm.\arabic{ALG@line}}
\newcommand{\textlabel}[2]{%
  \phantomsection%
  \def\@currentlabelname{\ensuremath{\mathcal{#1}}}%
  \label{#2}%
  \ensuremath{\mathcal{#1}}%
}
\makeatother

\newcommand{\proj}{\mathcal{P}}

\hypersetup{
  colorlinks=true,
  linkcolor=blue!50!black,
  citecolor=blue!50!black,
  urlcolor=blue!50!black
}

\usepackage{etoolbox}

\apptocmd{\normalsize}{%
  \setlength{\abovedisplayskip}{4pt plus 2pt minus 2pt}%
  \setlength{\belowdisplayskip}{4pt plus 2pt minus 2pt}%
  \setlength{\abovedisplayshortskip}{2pt plus 1pt minus 1pt}%
  \setlength{\belowdisplayshortskip}{2pt plus 1pt minus 1pt}%
}{}{}

\usepackage{orcidlink}
\usepackage{graphicx}
\usepackage{xcolor,soul}
\begin{document}
\title{Test functions with controlled locality via heterogeneous fixed-depth recursive space-filling orderings for multiobjective structural bias} 
\titlerunning{Test functions with controlled locality via fixed-depth space-filling orderings}
\author{Jakub K\r{u}dela\inst{1}\orcidlink{0000-0002-4372-2105} \and
Niki van Stein\inst{2}\orcidlink{0000-0002-0013-7969} \and
Anna V. Kononova\inst{2}\orcidlink{0000-0002-4138-7024}}
\institute{Brno University of Technology, Czech Republic\\\email{jakub.kudela@vutbr.cz} \and
LIACS, Leiden University, Netherlands\\
\email{\{n.van.stein,a.kononova\}@liacs.leidenuniv.nl}}
\authorrunning{K\r{u}dela et al.}
\maketitle              
\setcounter{footnote}{0} 
\begin{abstract}
Structural bias in multiobjective optimisation describes systematic nonuniformity in decision-space sampling that originates from the optimisation algorithm rather than the objective functions. Existing tests rely on deliberately uninformative landscapes lacking locality, potentially disrupting the search mechanisms they aim to assess. We propose a family of bi-objective test functions based on fixed-depth recursive space-filling orderings that introduce controlled locality. Standard Morton and Hilbert constructions map the decision space onto a linear Pareto front, allowing nonuniform sampling to be assessed through hypervolume (HV) and IGD$^+$. To address the observed loss of sensitivity in higher dimensionality, we introduce aggressive projected variants that prioritise a low-dimensional spatial partition while retaining the full-dimensional ordering. Experiments using symmetric Beta distributions to generate controlled boundary- and centre-concentrated sampling show that the standard constructions progressively lose sensitivity as dimensionality increases, with the response largely disappearing by $20$ dimensions. In contrast, both projected variants consistently distinguish uniform from nonuniform sampling across all tested configurations and retain a graded response up to $40$ dimensions. These results establish a basis for testing multiobjective structural bias on landscapes with controlled locality and for investigating its relationship with optimisation performance.

\end{abstract}

\section{Introduction} 
Structural bias (SB) is defined as a systematic nonuniformity in search-space sampling in the outcome of an iterative optimisation algorithm over a finite budget of evaluations, which originates from the algorithm itself rather than from the objective function~\cite{Kononova2015}. A recent publication~\cite{kudela2026structural} has extended this concept to the multiobjective setting and demonstrated the presence of SB for a selection of multiobjective optimisation algorithms from the PlatEMO package~\cite{Tian2017}. The implementation of tests for \textit{multiobjective structural bias} (MOSB) proposed in~\cite{kudela2026structural} is based on test functions extending the original \textit{deliberately uninformative} random objective function $f_0$, where, by design, the location of a point within the function's domain is decoupled from the function value at that point.
Considered from a different angle, this property translates into a \textit{lack of locality}: neighbouring points cannot be expected to have similar function values, regardless of how close they are. While crucial for the detection of SB, this is inconvenient for iterative optimisation algorithms that are largely built around the assumption of some degree of locality. Thus, a possible criticism of the existing procedures for SB testing (in both single- and multiobjective settings~\cite{Kononova2015,kudela2026structural}) is a \textit{mismatch} between the types of landscapes for which the considered algorithms are designed and the highly noisy $f_0$-based landscapes that these algorithms would not normally `encounter'. A possible consequence of this mismatch is that the search logic encoded by the algorithm is broken by the test landscape. In this paper, we investigate whether it is possible to design test functions with more realistic landscapes in terms of locality, which do not break the algorithm's search logic but still permit meaningful test procedures for \textit{characterising multiobjective structural bias}. At present, answering this question for MOSB appears to us to be simpler than for single-objective SB. 
Moreover, we aim to demonstrate the effect of MOSB on performance in cases where the constructed function has to have one additional property: the full Pareto front can be recovered \textit{only if} the whole decision space is searched over uniformly. 

\section{Background}
\textbf{Locality in single- and multiobjective optimisation.}
In single-objective optimisation (SOO), locality describes the relationship between proximity in decision space and similarity in objective values: small changes in decision variables tend to produce small changes in the objective value~\cite{rothlauf2006representations}. Most iterative heuristics, including local search, population-based methods and model-based methods such as Bayesian Optimisation, exploit this relationship. When it is absent, as for the random $f_0$, the landscape provides no exploitable neighbourhood structure.

In multiobjective optimisation (MOO), locality becomes more complex because relationships between decision and objective spaces, as well as interactions between objectives, must be considered~\cite{Grimme2021}. Three related aspects are relevant:
\begin{enumerate*}[label=(\roman*)]
    \item \emph{decision-space locality}, describing how neighbouring solutions map to objective vectors;
    \item \emph{objective-\mbox{space} locality}, concerning whether nearby objective vectors correspond to nearby solutions in decision space, which is not guaranteed, particularly for disconnected Pareto sets; and
    \item \emph{localness}, which, unlike locality, concerns optimality within a neighbourhood: locally efficient points are not dominated by other points in their decision-space neighbourhood, allowing multiple locally efficient sets to coexist and giving rise to multimodality in MO landscapes.
\end{enumerate*}
The distinction between locality and localness is therefore important for understanding \textit{multimodal} MOO. In particular, locally efficient sets need not act as isolated traps: their basins of attraction may overlap, potentially allowing search to move from dominated towards dominating efficient sets~\cite{Grimme2021}. Thus, characterising MO landscapes requires considering not only the individual objectives but also their interactions and the resulting dominance structure.

\noindent\textbf{Multiobjective performance indicators.}
Performance of multiobjective optimisation methods is measured on sets approximating the Pareto front by computing performance indicators. For such comparisons to be consistent with Pareto dominance, indicators should be Pareto compliant~\cite{Knowles2002,Zitzler2003}. Hypervolume (HV), which measures the objective-space region dominated by a solution set with respect to a reference point, is strictly Pareto compliant: a strictly dominating set receives a strictly better HV value \cite{ZitzlerThiele1999,Knowles2002,Knowles2003}. IGD+ measures the distance from a reference set representing the Pareto front to an approximation set and is weakly Pareto compliant: a dominating set cannot receive a worse value, although the two sets may receive the same value \cite{Ishibuchi2015a,Ishibuchi2015b}.

\noindent\textbf{Recursive space-filling orderings.}
Consider the $D$-dimensional unit hypercube $[0,1]^D$, $D>1$. At recursion depth $k\geq1$, each coordinate axis is partitioned into $2^k$ equal intervals,
\begin{equation*}
I_{k,j}=
\begin{cases}
[j2^{-k},(j+1)2^{-k}), & j=0,\ldots,2^k-2,\\
[(2^k-1)2^{-k},1], & j=2^k-1.
\end{cases}
\end{equation*}
These intervals induce a partition
$\mathcal{C}_{k,D}=\{I_{k,j_1}\times\cdots\times I_{k,j_D}:j_1,\ldots,j_D\in\{0,\ldots,2^k-1\}\}$
of $[0,1]^D$ into $2^{kD}$ non-overlapping $D$-dimensional cells. A depth-$k$ \textit{space-filling ordering} is a bijection
$\pi_k:\{0,\ldots,2^{kD}-1\}\rightarrow\mathcal{C}_{k,D}$,
so that $\pi_k(i)$ is the cell occupying position $i$ in the ordering and every cell of $\mathcal{C}_{k,D}$ occurs exactly once.
A \textit{recursive space-filling ordering} (RSFO) is a sequence $\{\pi_k\}_{k\geq1}$ of such orderings related by recursive refinement. Each cell in $\mathcal{C}_{k,D}$ is subdivided into $2^D$ child cells at depth $k+1$, and $\pi_{k+1}$ is obtained by replacing each cell in $\pi_k$ by an ordering of its children according to the recursive rule of the particular RSFO. Increasing $k$ therefore increases the \textit{resolution} of the spatial discretisation while preserving the recursively defined ordering structure.

\begin{figure}[t]
\centering

\begin{subfigure}[t]{0.47\textwidth}
\centering
\resizebox{\linewidth}{!}{%
\begin{tikzpicture}[
    curve/.style={thick},
    grid/.style={gray!35, very thin}
]
\begin{scope}[xshift=0cm]
    \draw[grid] (0,0) grid (2,2);
    \draw[curve]
        (0.5,1.5) --
        (0.5,0.5) --
        (1.5,0.5) --
        (1.5,1.5);
\end{scope}
\draw[->, thick] (2.25,1) -- (2.75,1);
\begin{scope}[xshift=3cm]
    \draw[grid, step=0.5] (0,0) grid (2,2);
    \draw[curve]
        (0.25,1.75) --
        (0.25,1.25) --
        (0.75,1.25) --
        (0.75,1.75) --
        (1.25,1.75) --
        (1.75,1.75) --
        (1.75,1.25) --
        (1.25,1.25) --
        (1.25,0.75) --
        (1.75,0.75) --
        (1.75,0.25) --
        (1.25,0.25) --
        (0.75,0.25) --
        (0.75,0.75) --
        (0.25,0.75) --
        (0.25,0.25);
\end{scope}
\draw[->, thick] (5.25,1) -- (5.75,1);
\begin{scope}[xshift=6cm]
    \draw[grid, step=0.25] (0,0) grid (2,2);
    \draw[curve]
      (0.125,1.875) --
      (0.375,1.875) --
      (0.375,1.625) --
      (0.125,1.625) --
      (0.125,1.375) --
      (0.125,1.125) --
      (0.375,1.125) --
      (0.375,1.375) --
      (0.625,1.375) --
      (0.625,1.125) --
      (0.875,1.125) --
      (0.875,1.375) --
      (0.875,1.625) --
      (0.625,1.625) --
      (0.625,1.875) --
      (0.875,1.875) --
      (1.125,1.875) --
      (1.125,1.625) --
      (1.375,1.625) --
      (1.375,1.875) --
      (1.625,1.875) --
      (1.875,1.875) --
      (1.875,1.625) --
      (1.625,1.625) --
      (1.625,1.375) --
      (1.875,1.375) --
      (1.875,1.125) --
      (1.625,1.125) --
      (1.375,1.125) --
      (1.375,1.375) --
      (1.125,1.375) --
      (1.125,1.125) --
      (1.125,0.875) --
      (1.125,0.625) --
      (1.375,0.625) --
      (1.375,0.875) --
      (1.625,0.875) --
      (1.875,0.875) --
      (1.875,0.625) --
      (1.625,0.625) --
      (1.625,0.375) --
      (1.875,0.375) --
      (1.875,0.125) --
      (1.625,0.125) --
      (1.375,0.125) --
      (1.375,0.375) --
      (1.125,0.375) --
      (1.125,0.125) --
      (0.875,0.125) --
      (0.625,0.125) --
      (0.625,0.375) --
      (0.875,0.375) --
      (0.875,0.625) --
      (0.875,0.875) --
      (0.625,0.875) --
      (0.625,0.625) --
      (0.375,0.625) --
      (0.375,0.875) --
      (0.125,0.875) --
      (0.125,0.625) --
      (0.125,0.375) --
      (0.375,0.375) --
      (0.375,0.125) --
      (0.125,0.125);
\end{scope}
\end{tikzpicture}%
}
\end{subfigure}%
\hspace{0.06\textwidth}%
\begin{subfigure}[t]{0.47\textwidth}
\centering
\resizebox{\linewidth}{!}{%
\begin{tikzpicture}[
    curve/.style={thick},
    grid/.style={gray!35, very thin}
]
\begin{scope}[xshift=0cm]
    \draw[grid] (0,0) grid (2,2);
    \draw[curve]
        (0.5,1.5) --
        (1.5,1.5) --
        (0.5,0.5) --
        (1.5,0.5);
\end{scope}
\draw[->, thick] (2.25,1) -- (2.75,1);
\begin{scope}[xshift=3cm]
    \draw[grid, step=0.5] (0,0) grid (2,2);
    \draw[curve]
        (0.25,1.75) --
        (0.75,1.75) --
        (0.25,1.25) --
        (0.75,1.25) --
        (1.25,1.75) --
        (1.75,1.75) --
        (1.25,1.25) --
        (1.75,1.25) --
        (0.25,0.75) --
        (0.75,0.75) --
        (0.25,0.25) --
        (0.75,0.25) --
        (1.25,0.75) --
        (1.75,0.75) --
        (1.25,0.25) --
        (1.75,0.25);
\end{scope}
\draw[->, thick] (5.25,1) -- (5.75,1);
\begin{scope}[xshift=6cm]
    \draw[grid, step=0.25] (0,0) grid (2,2);
    \foreach \x in {0,0.5,1,1.5}
      \foreach \y in {0,0.5,1,1.5} {
        \draw[curve]
          (\x+0.125,\y+0.375) --
          (\x+0.375,\y+0.375) --
          (\x+0.125,\y+0.125) --
          (\x+0.375,\y+0.125);
      }
    \draw[curve]
      (0.375,1.625) -- (0.125,1.375)
      (0.375,1.125) -- (0.625,1.875)
      (0.875,1.625) -- (0.625,1.375)
      (0.875,1.125) -- (1.125,1.875)
      (1.375,1.625) -- (1.125,1.375)
      (1.375,1.125) -- (1.625,1.875)
      (1.875,1.625) -- (1.625,1.375)
      (1.875,1.125) -- (0.125,0.875)
      (0.375,0.625) -- (0.125,0.375)
      (0.375,0.125) -- (0.625,0.875)
      (0.875,0.625) -- (0.625,0.375)
      (0.875,0.125) -- (1.125,0.875)
      (1.375,0.625) -- (1.125,0.375)
      (1.375,0.125) -- (1.625,0.875)
      (1.875,0.625) -- (1.625,0.375);
\end{scope}
\end{tikzpicture}%
}
\end{subfigure}

\caption{First three recursion depths of the \textit{Hilbert} (left) and \textit{Morton} (right) recursive space-filling orderings for dimensionality $D=2$.}\label{fig:sketch_space-filling-curves}
\end{figure}
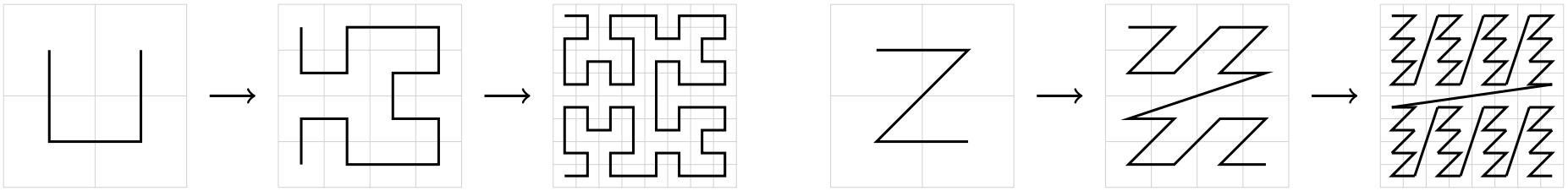
RSFOs are closely related to classical \textit{space-filling maps}. If the recursive construction induces, in the limit $k\rightarrow\infty$, a continuous surjection
$\phi:[0,1]\rightarrow[0,1]^D$,
then $\phi$ is a space-filling map: every point $\mathbf{x}\in[0,1]^D$ has at least one preimage $t\in[0,1]$ such that $\phi(t)=\mathbf{x}$. Continuity of such a limiting map is not, however, required for an RSFO, which is defined through the recursively refined finite-depth orderings $\pi_k$.
Two RSFOs considered in this work are the \textit{Hilbert} and \textit{Morton} (also known as Z-order) constructions~\cite{Butz1971,Skilling2004}, see \cref{fig:sketch_space-filling-curves}: the former has a continuous space-filling map as its limit, whereas the latter provides a recursively refined spatial ordering without satisfying this continuity condition.
The two constructions differ in the ordering assigned to the cells and, consequently, in their \textit{locality} properties~\cite{Moon2001} in the following sense: proximity in the one-dimensional ordering can correspond to spatial proximity in $[0,1]^D$ to different degrees. Connecting representative points of consecutively ordered cells at a fixed recursion depth $k$ produces a finite path $P_k$ through the discretised $D$-dimensional domain.

\noindent\textbf{Functions used for testing for multiobjective structural bias.} 
Consider a bi-objective minimisation problem:
\begin{equation}
    F(x)=(f_1(x),f_2(x)),\qquad x\in[0,1]^D,
\end{equation}
with the somewhat unusual \textit{requirement} \textlabel{R}{def:req} that every represented decision point should be Pareto optimal, distinct represented decision points should have distinct objective vectors and, additionally, some notion of locality should be preserved\footnote{Requirement \nameref{def:req} is introduced to allow testing the performance of algorithms for uniformity of search across the domain.}. A convenient way to guarantee these properties is to construct an injective scalar ordering $h$ and set:
\begin{equation}
    F(x)=\bigl(h(x),\,1-h(x)\bigr),\qquad x\in[0,1]^D.
    \label{eq:complementary}
\end{equation}
For any $x,y$ with $h(x)<h(y)$, the first objective prefers $x$ while the second prefers $y$, so neither point dominates the other. If $h$ is injective, their objective vectors are also distinct.
Construction of all functions $\{f_1,f_{\{2,3,4\}}^{\{\alpha,\beta,\gamma\}},f_5\}$ from the suite for testing for MOSB proposed in~\cite{kudela2026structural} is done, in effect, via random maps of a unit interval to a finite hyperrectangle\footnote{Similarly, in the single-objective case, $f_0$ is a random map of a unit interval to itself.}.
To fulfil requirement \nameref{def:req}, we base the design of new functions in \cref{sect:design} on function $f_5$ from~\cite{kudela2026structural}, which also follows the structure of \cref{eq:complementary}. 

\section{Locality-preserving test functions based on fixed-depth recursive space-filling orderings}\label{sect:design}
\begin{figure}[!t]
    \centering
    \includegraphics[height=0.45\linewidth,trim=0mm 0mm 145mm 4mm,clip]{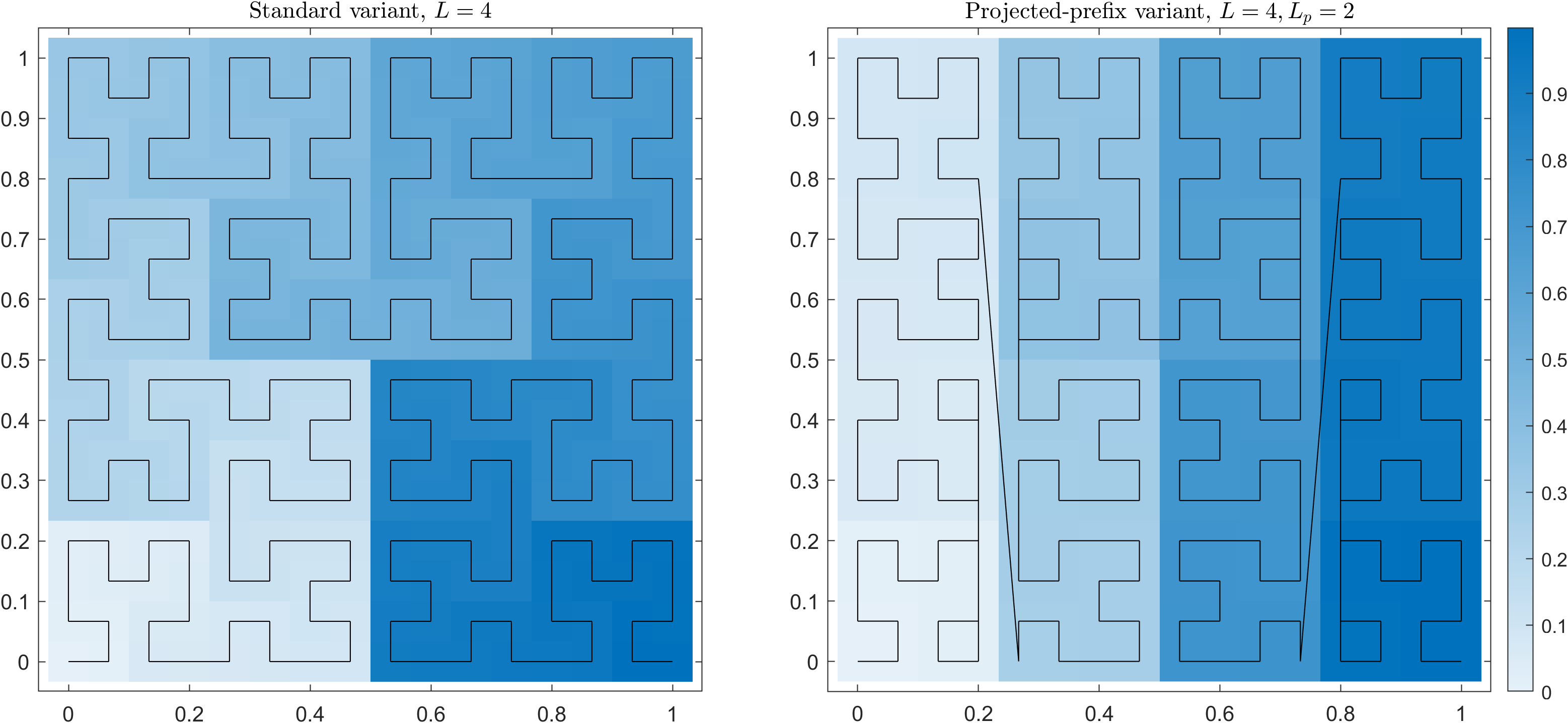}
    \includegraphics[height=0.45\linewidth,trim=0mm 0mm 145mm 4mm,clip]{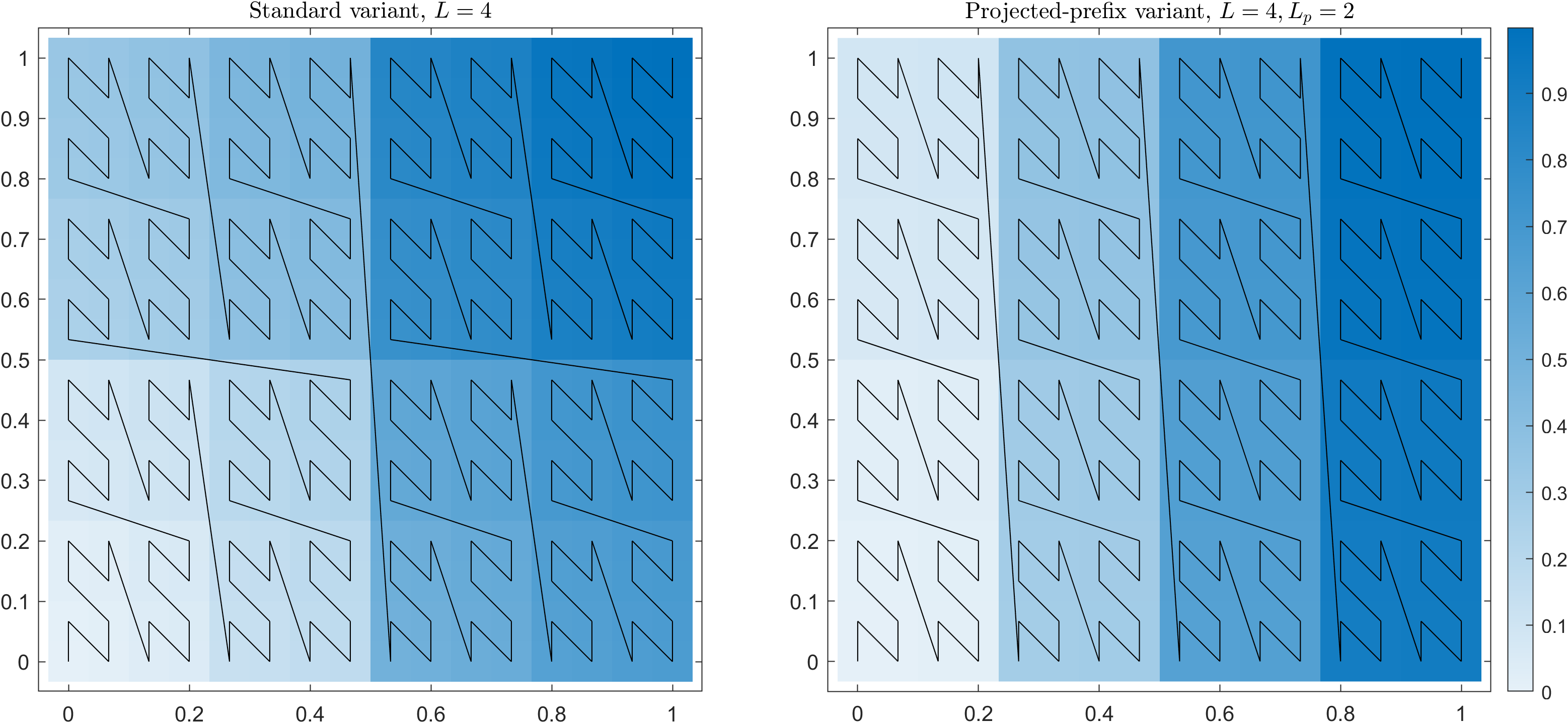}
    \includegraphics[height=0.45\linewidth,trim=253mm 0mm 0mm 4mm,clip]{figs/standard_vs_prefix_morton.png}
    \caption{Utility function $h$ based on variants of Hilbert (left) and Morton (right) curves in $D=2$, $L=4$: black lines define the path taken through the domain cells, while values of $h$ are shown in colour.}\label{fig:space-filling-curves}
\end{figure}

The proposed bi-objective test functions are built by:
\begin{enumerate*}[label=(\roman*)]
    \item discretising the function domain of arbitrary dimensionality $D$ into cells; 
    \item applying a recursive space-filling ordering of fixed recursion depth $k$ to identify the order of traversing the cells (the path);
    \item assigning as $h$ the step function with values in $[0,1]$ uniformly spread along the path;
    \item constructing the bi-objective formulations in the form \cref{eq:complementary}, where locality is preserved and controlled via the choice of particular RSFO and the fixed value of $k$. 
\end{enumerate*}
The exact construction of the benchmark and the meaning of all parameters are discussed in more detail in the sections below. Two RSFOs used in this paper are shown in \cref{fig:space-filling-curves}.

The constructed benchmarks should fulfil four goals:
\begin{enumerate*}[label=(\roman*)]
    \item all distinct represented decision-space cells are mutually nondominated;
    \item all distinct represented cells have distinct scalar codes, subject only to numerical precision;
    \item better spread along the scalar order should reward more uniform coverage of the decision space; and
    \item the strength of that coupling should remain useful as $D$ grows.
\end{enumerate*}
The first three goals motivate the standard variants; the fourth motivates the aggressive projected extension (\cref{sect:aggressive}). 

\subsection{Finite-resolution representation}\label{sect:fin_res}
Let $L\ge 1$ be the number of binary resolution bits \textit{per coordinate} and define $M=2^L$.
Each $x=(x_1,\ldots,x_D)\in[0,1]^D$ is assigned to a grid cell:
\begin{equation}
    q_i(x)=\min\{M-1,\lfloor Mx_i\rfloor\},
    \label{eq:quantization}
\end{equation}
where $q_i\in\{0,\ldots,M-1\}$. The special treatment of $x_i=1$ assigns the right boundary to the last cell. Thus, the numerical benchmark distinguishes $2^{D\cdot L}$ represented cells. Points within the same cell intentionally share the same code; in the ideal infinite-bit construction, this quantisation can be refined without bound.
We write the $L$-bit representation of $q_i$ as $q_i=(b_{i,1}b_{i,2}\cdots b_{i,L})_2$,
where $b_{i,1}$ is the most significant bit. A discrete space-filling ordering maps the integer vector $q=(q_1,\ldots,q_D)$ bijectively to an integer code $C(q)\in\{0,\ldots,2^{D\cdot L}-1\}$.
The normalised scalar coordinate is $h(q)=\frac{C(q)}{2^{D\cdot L}}$. In our implementation, when the complete code fits in a \texttt{uint64}, the implementation also stores its integer representation. Otherwise, the scalar parameter $h$ is obtained directly by accumulating the code bits as a binary fraction, $h=\sum_{i=1}^{DL} b_i2^{-i}$, thereby avoiding integer overflow, although the usual double-precision limit remains.

\subsubsection{Method 1: Morton benchmark}
Morton ordering interleaves the coordinate bits level by level \cite{Morton1966}. With the convention above, the scalar code is the binary word:
\begin{equation}
    C_M(q)
    =
    (b_{1,1}\,b_{2,1}\cdots b_{D,1}\,
     b_{1,2}\cdots b_{D,2}\,\cdots\,
     b_{1,L}\cdots b_{D,L})_2.
    \label{eq:mortoncode}
\end{equation}
Equivalently,
\begin{equation}
    h_M(x)
    =
    \sum_{\ell=1}^{L}\sum_{i=1}^{D}
    b_{i,\ell}\,2^{-[(\ell-1)D+i]}.
    \label{eq:mortonfraction}
\end{equation}
The first $D$ bits identify one of the $2^D$ half-sized subhypercubes, the next $D$ bits identify a child of that subhypercube, and so forth. Hence the ordering has an explicit hierarchical interpretation.
Morton order is computationally simple (see Section A in the Supplementary Material): quantisation and bit interleaving are sufficient. Its main limitation is \textit{locality}: consecutive scalar codes are not always neighbouring cells in the hypercube; large spatial jumps can occur at boundaries between recursively ordered blocks. 

\subsubsection{Method 2: Hilbert-order benchmark}
A Hilbert ordering recursively traverses all cells while maintaining much stronger local continuity between consecutive cells. Algorithms for multidimensional Hilbert indexing were developed in \cite{Butz1971}; the implementation used here follows the compact bit-transpose/Gray-code formulation associated with \cite{Skilling2004}. Theoretical and empirical studies show that Hilbert order has strong clustering/locality properties when multidimensional data are mapped to one dimension \cite{Moon2001}.

At resolution $L$, let $T_H:\{0,\ldots,2^L-1\}^D \rightarrow \{0,\ldots,2^L-1\}^D$ be the Cartesian-to-Hilbert transpose transformation. The transformed axes $z=T_H(q)$ are bit-interleaved in the same manner as in \cref{eq:mortoncode}. This produces the Hilbert integer index $C_H(q)$ and normalised scalar $h_H(x)=\frac{C_H(q(x))}{2^{D\cdot L}}$.

The Hilbert transformation is more involved than Morton interleaving (see Section A in the Supplementary Material), but the resulting one-dimensional order better preserves multidimensional locality. This distinction is useful experimentally: the two functions have exactly the same linear Pareto front and the same number of represented cells, but they differ in how decision-space neighbourhoods are unfolded onto that front. 

\subsection{Selected performance indicators respond to the scalar ordering}\label{sect:scalar_order} 
For the front $F=(t,1-t)$ and the HV reference point $(1,1)$, let the scalar values of a nondominated approximation be sorted as $0<t_1<\cdots<t_n<1$ and define gaps $g_0=t_1, g_i=t_{i+1}-t_i, g_n=1-t_n$. Then, the hypervolume is:
\begin{equation}
    HV
    =
    \frac12-\frac12\sum_{i=0}^{n}g_i^2.
    \label{eq:hvgap}
\end{equation}
Thus, HV directly penalises uneven gaps in the one-dimensional ordering.

For continuous IGD+ using a uniform reference distribution along the complete front, the modified distance between reference parameter $t$ and approximation parameter $s$ reduces to $|s-t|$. Consequently,
\begin{equation}
    IGD^+_{\mathrm{cont}}
    =
    \frac{g_0^2}{2}
    +\frac14\sum_{i=1}^{n-1}g_i^2
    +\frac{g_n^2}{2}.
    \label{eq:igdgap}
\end{equation}
Both indicators therefore reward a well-spread set of scalar codes. The benchmark design problem is to make those scalar gaps informative about multidimensional coverage.

\subsection{Aggressive projected variants}\label{sect:aggressive}
\begin{figure}[!t]
    \centering
    \includegraphics[width=0.47\linewidth,trim=0mm 0mm 0mm 0mm,clip]{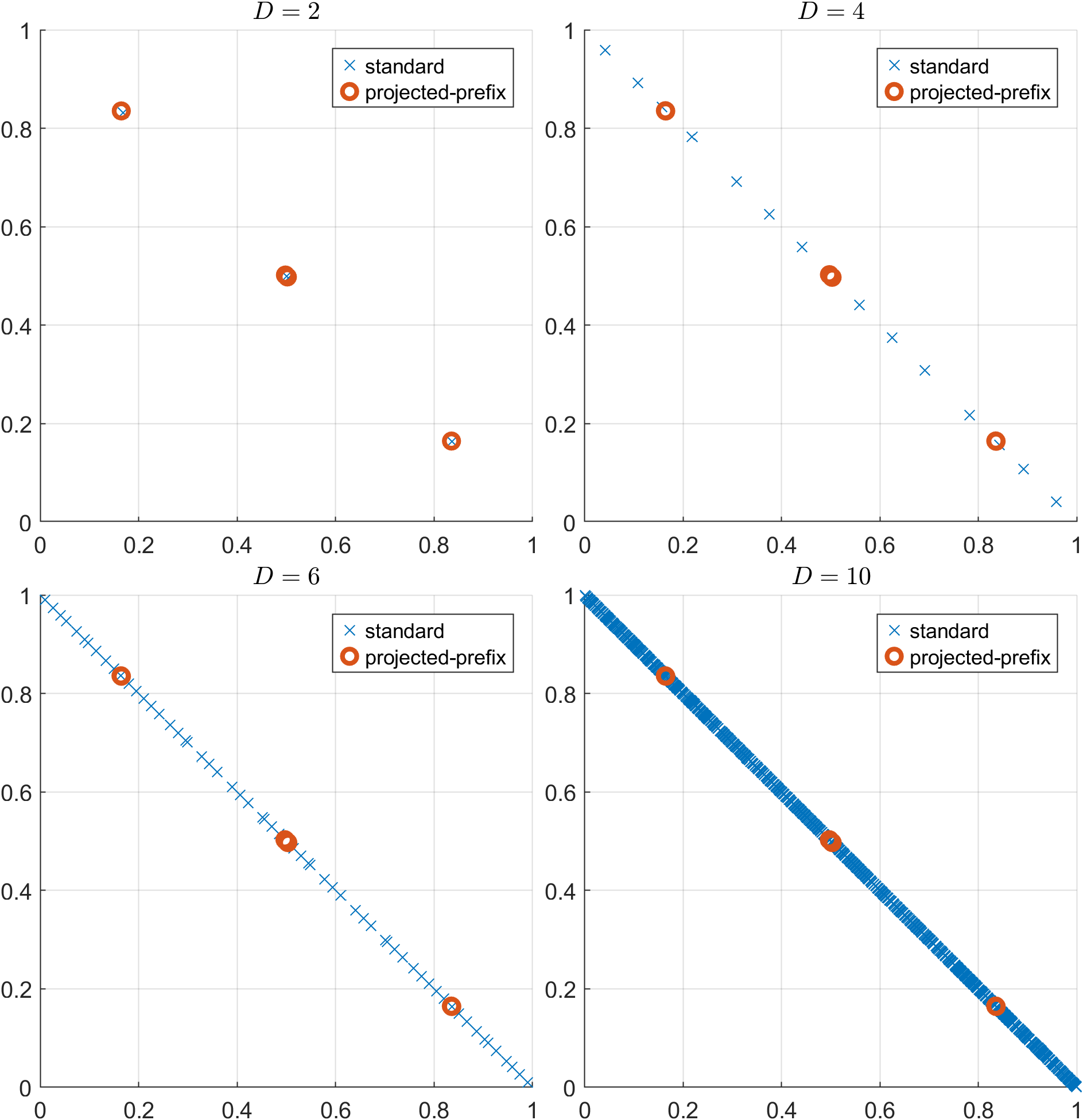}
    \hspace{0.01\linewidth}
    \includegraphics[width=0.47\linewidth,trim=0mm 0mm 0mm 0mm,clip]{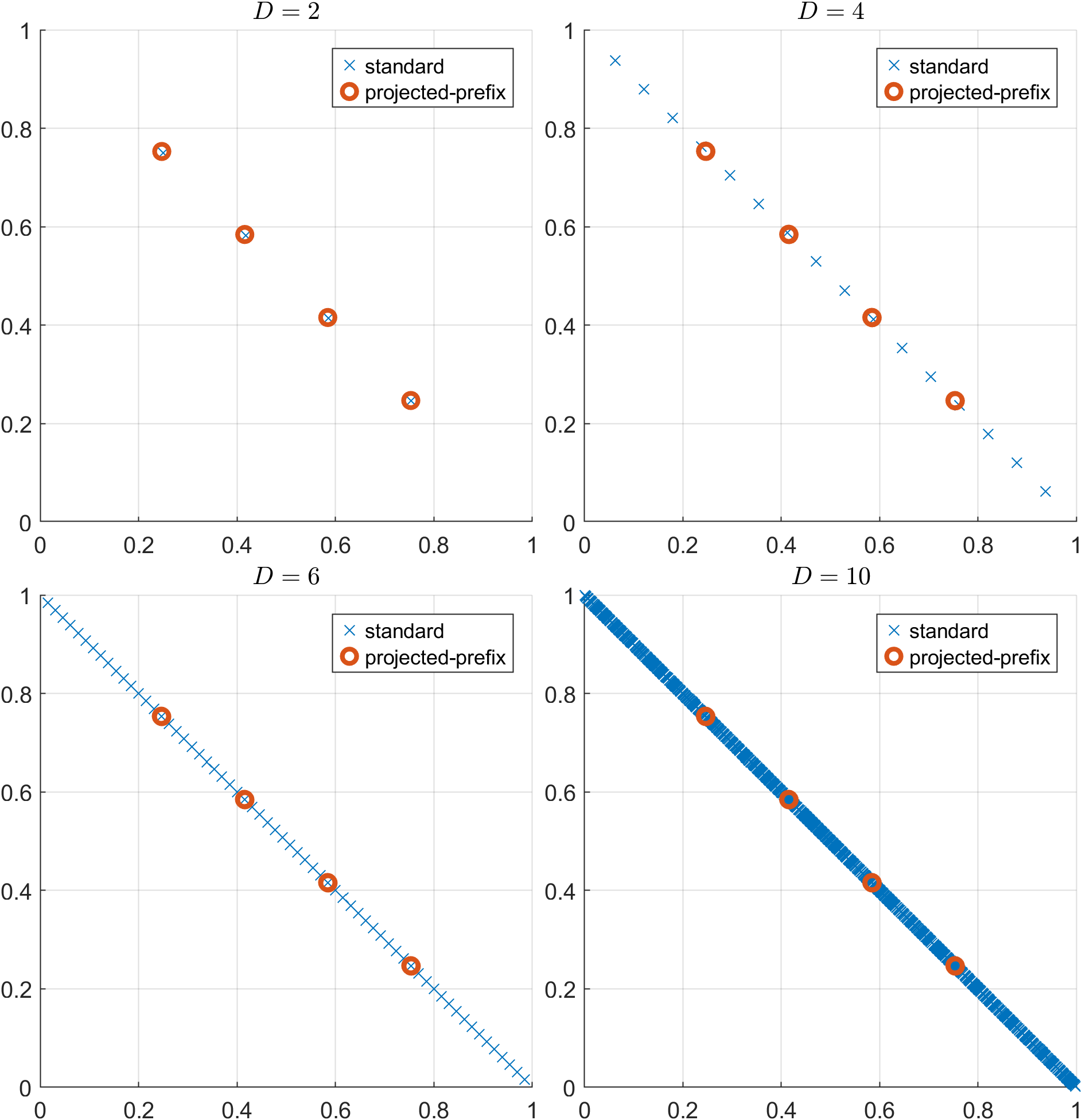}
    \caption{Pareto fronts obtained through uniform sampling on $[0.49,0.51]^D$ (2000 samples) constructed with standard and aggressive variants of Hilbert (left) and Morton (right) curves.}\label{fig:attenuation_reason}
\end{figure}

One drawback of the two RSFO variants is that, in higher dimensionality, certain regions of the domain contain a wide range of $h$ values (e.g., the curves come very close to these regions multiple times). This effect is exemplified in~\cref{fig:attenuation_reason}, where highly biased search in the centre of the space (in the example, uniformly sampled points in $[0.49,0.51]^D$) produces a progressively improving coverage of the Pareto front as the dimensionality increases. This phenomenon is the reason we introduce the aggressive projected variants described below.

\begin{figure}[!t]
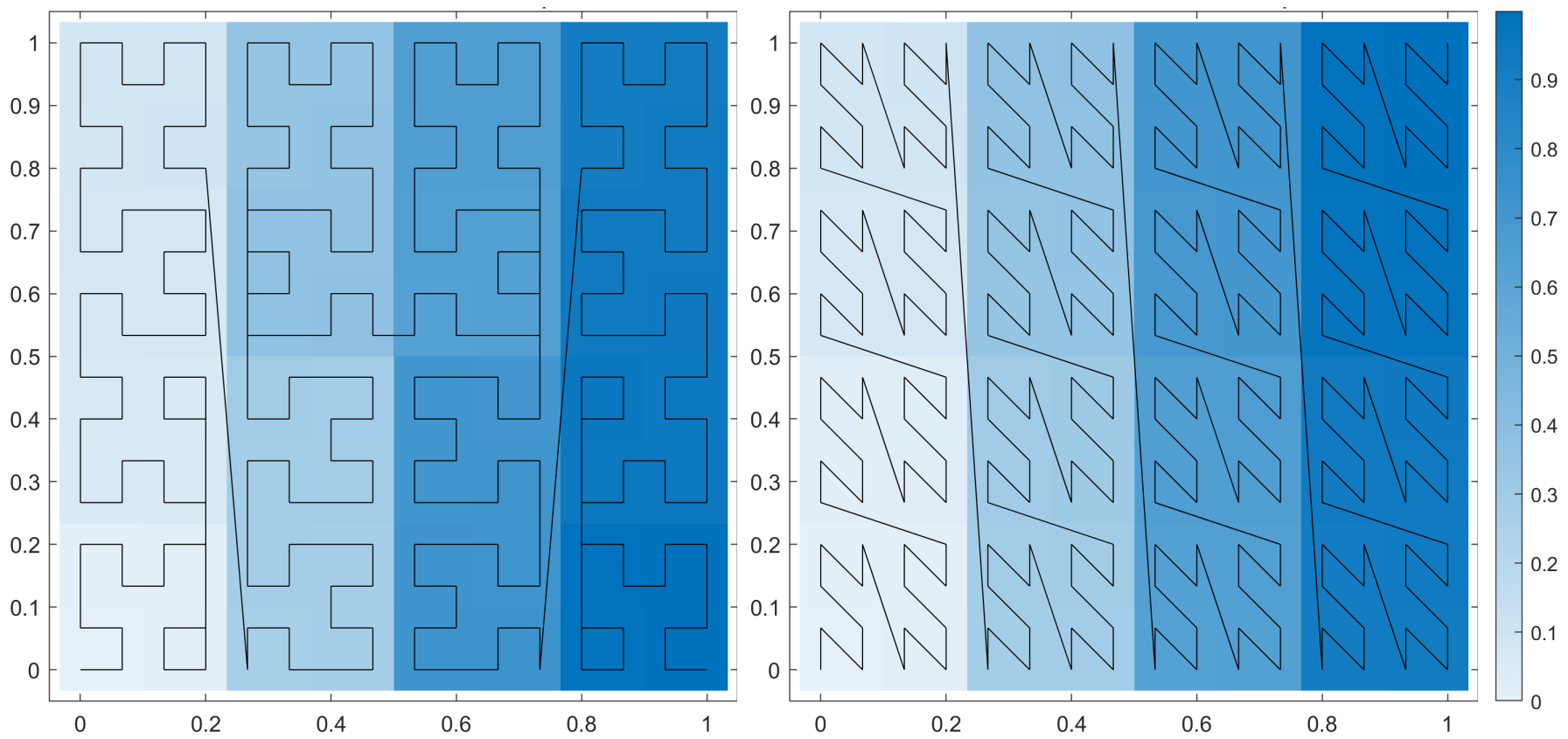

    \centering
    \includegraphics[height=0.45\linewidth,trim=133mm 0mm 13mm 4mm,clip]{figs/standard_vs_prefix_hilbert.png}
    \includegraphics[height=0.45\linewidth,trim=133mm 0mm 13mm 4mm,clip]{figs/standard_vs_prefix_morton.png}
    \includegraphics[height=0.45\linewidth,trim=253mm 0mm 0mm 4mm,clip]{figs/standard_vs_prefix_morton.png}
    \caption{Utility function $h$ based on \textit{aggressive} variants of Hilbert (left) and Morton (right) curves in $D=2$ (with $k=1, L=4, L_p=2$): black lines define the path taken by the curves through the domain, while values of $h$ are shown in colour. Compare with~\cref{fig:space-filling-curves}.}\label{fig:aggressive-curves}
\end{figure}

\noindent\textbf{High-dimensional attenuation of the standard mappings.}
The standard mappings recursively refine all $D$ coordinates at every level. After $L_p$ complete refinement levels, the hypercube domain has been divided into $2^{D\cdot L_p}$ equal-volume binary-encoded cells, and each such block occupies a scalar interval of width
\begin{equation}
    \Delta h_{\mathrm{base}}=2^{-D\cdot L_p}.
    \label{eq:basewidth}
\end{equation}
This exponential dependence on $D$ means that a spatial deficiency that is obvious in decision space can correspond to an extremely narrow interval of the scalar order. Since \cref{eq:hvgap,eq:igdgap} operate on scalar gaps, the indicator difference caused by such a deficiency can become numerically and statistically small in high dimensionality.

This behaviour is consistent with the broader theory of Hilbert-based sampling: \cite{HeOwen2016} show that deterministic Hilbert-curve sampling has star-discrepancy bounds of order $O(n^{-1/D})$ for $D\ge2$, explicitly exhibiting deterioration with dimension. Their result concerns sampling rather than the present benchmark construction, but it reflects the same geometric difficulty: one-dimensional stratification becomes progressively weaker as a proxy for full-dimensional uniformity when $D$ increases.

\noindent\textbf{Construction}
To preserve a visible decision-space signal as $D$ grows, we select a projection $\proj=(p_1,\ldots,p_k), 1\le k\le D$, with $k$ kept small, typically $k=2$ or $3$. Let $L_p\le L$ denote the \textit{aggressive prefix depth}. From each selected full-grid coordinate $q_{p_j}$, we retain only its $L_p$ most significant bits, $r_j=\left\lfloor\frac{q_{p_j}}{2^{L-L_p}}\right\rfloor, j=1,\ldots,k$. The $k$-vector $r$ identifies one of $2^{kL_p}$ equal-volume cells in the selected projection. We apply either the Morton or Hilbert ordering in this $k$-dimensional projected grid to obtain $C_P(r)\in\{0,\ldots,2^{kL_p}-1\}$. Separately, we compute the full $D$-dimensional code $C_D(q)$ at resolution $L$, and define $h_D(x)=\frac{C_D(q(x))}{2^{D\cdot L}}$. The aggressive scalar is:
\begin{equation}
    h_A(x)
    =
    \frac{C_P(r(x))+h_D(x)}{2^{kL_p}}.
    \label{eq:aggressive}
\end{equation}
Equivalently, in exact finite-bit arithmetic,
\begin{equation}
    h_A(x)
    =
    \frac{C_P(r(x))\,2^{D\cdot L}+C_D(q(x))}
         {2^{kL_p+D\cdot L}}.
    \label{eq:aggressiveinteger}
\end{equation}
Thus, the projected code forms the most significant prefix, while the complete original code forms the suffix. The objectives are again $F_A(x)=\bigl(h_A(x),1-h_A(x)\bigr)$.
For pseudocode, see Section A in the Supplementary Material. 

\noindent\textbf{Why the aggressive variant is more dimension-robust}
The standard code assigns the first $L_p$ refinement levels of the entire $D$-dimensional hypercube domain to $D\cdot L_p$ leading bits. The corresponding scalar scale is \cref{eq:basewidth}. The aggressive construction instead assigns the selected $k$-dimensional coarse partition to the first $kL_p$ bits, so one projected partition occupies an interval of width $\Delta h_{\mathrm{aggr}}=2^{-kL_p}$. The ratio is therefore $\frac{\Delta h_{\mathrm{aggr}}}{\Delta h_{\mathrm{base}}}=2^{(D-k)L_p}$. For fixed $k$ and $L_p$, this gain grows exponentially with $D$. A missing or severely underrepresented projected partition therefore creates a front gap whose scale is controlled by $k$, not by the ambient dimension $D$.

This modification is particularly relevant for HV and IGD+ because both penalise squared scalar gaps; see \cref{eq:hvgap,eq:igdgap}. If a coverage defect generates a gap of characteristic size $\Delta h$, its direct contribution is of order $(\Delta h)^2$. Replacing $\Delta h_{\mathrm{base}}$ by $\Delta h_{\mathrm{aggr}}$ can therefore amplify the indicator-level signal by an even larger factor. The exact realised change still depends on the complete approximation set, so this scaling should be interpreted as a sensitivity argument rather than as a universal closed-form gain in HV or IGD+.

\begin{figure}[!t]
\centering
\includegraphics[width=0.485\linewidth]{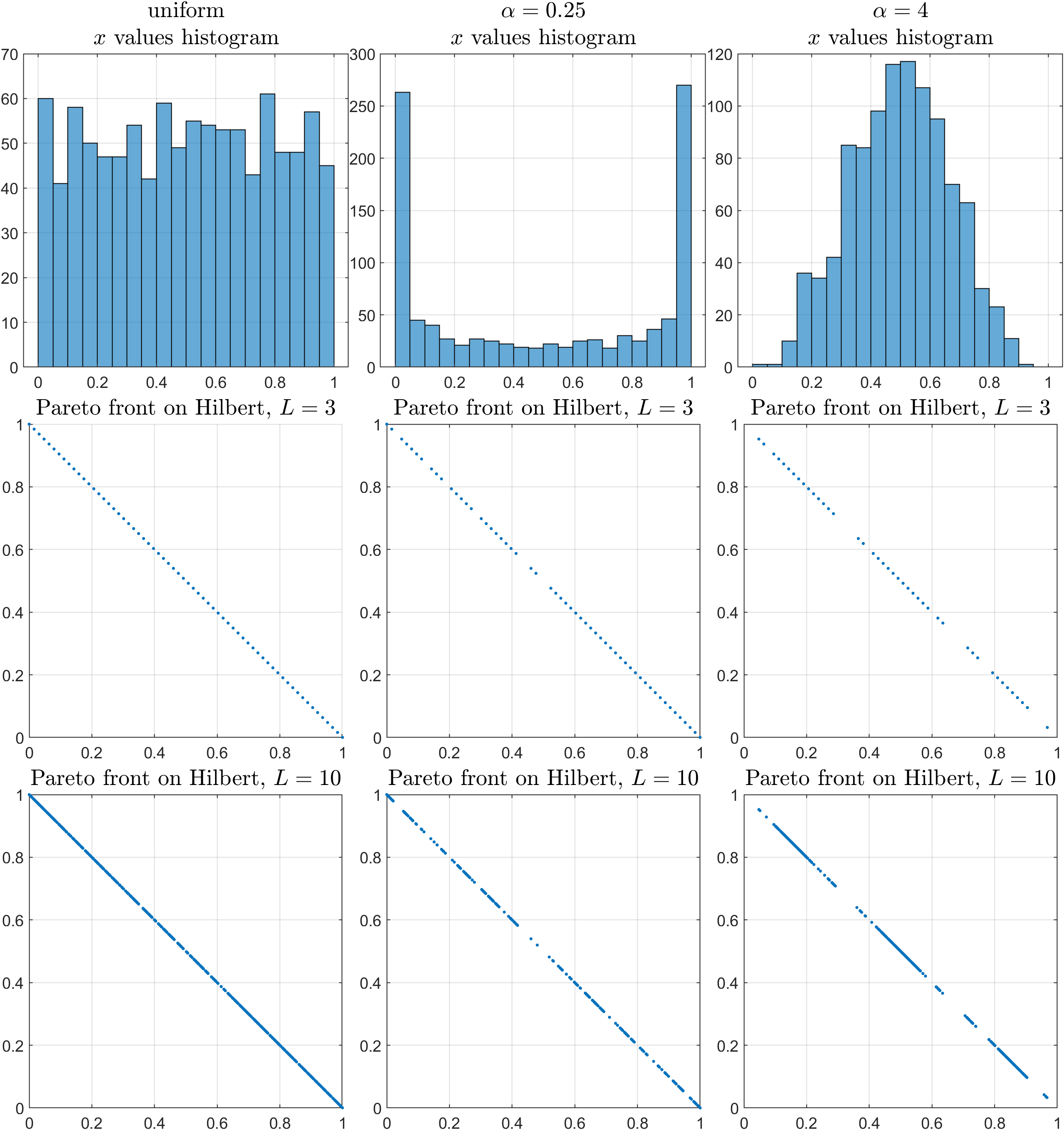}
\hspace{0.01\linewidth}
\includegraphics[width=0.485\linewidth]{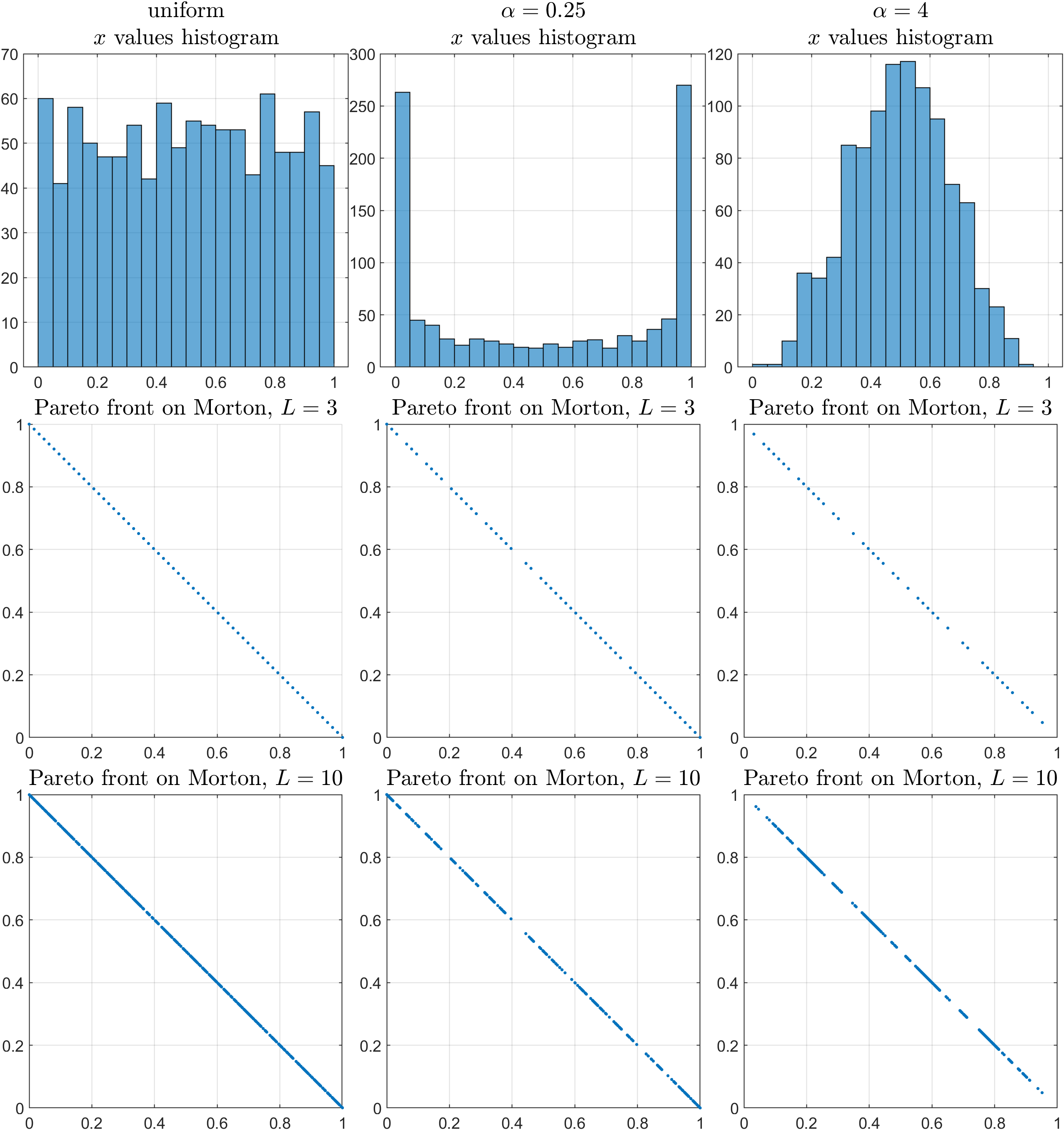}
\caption{One sample in $D=2$ and $N=512$ showing the difference between the obtained Pareto fronts on the Hilbert (left) and Morton (right) response for three Beta sweep variants (uniform, $\alpha = 0.25$, $\alpha = 4$) on two values of $L = \{3,10\}$ (which correspond to $2^6$ and $2^{20}$ possible unique $h$ values, respectively). 
}
\label{fig:simple_visualization}
\end{figure}

\section{Experiments}\label{sec:experiment}
The computational study isolates one simple form of nonuniform decision-space sampling and asks whether the proposed mappings transfer that nonuniformity to standard objective-space indicators. In the experiment, every coordinate is sampled independently from the same symmetric Beta distribution,
\begin{equation}
    X_j \sim \operatorname{Beta}(\alpha,\alpha),
    \qquad j=1,\ldots,D,
    \label{eq:beta}
\end{equation}
so $\alpha<1$ produces boundary-concentrated samples, $\alpha=1$ is exactly uniform, and $\alpha>1$ produces centre-concentrated samples. Fig.~\ref{fig:simple_visualization} exemplifies the effect of different distributions on the obtained Pareto fronts for the two proposed variants.
Three main hypotheses were tested:
\begin{description}
    \item[H1: controlled bias.] For a fixed benchmark instance, $\alpha=1$ should give the best mean HV and IGD$^+$ values, and the degradation should increase as $\alpha$ moves farther into the boundary-biased or centre-biased regimes.
    \item[H2: dimensional attenuation.] For the standard Morton and Hilbert mappings, the separation between $\alpha\ne1$ and $\alpha=1$ should diminish as the dimensionality increases.
    \item[H3: aggressive retention.] With a fixed aggressive projected dimension $k$, the aggressive variants should preserve substantially more of the Beta-induced separation as $D$ grows.
\end{description}

\noindent\textbf{Experimental design.}
The full factorial design used $\{D \in \{2,3,5,10,20,40\}$, $N \in \{64,256,1024\}, \alpha \in \{0.25,0.5,0.75,1,1.5,2,4\}\}$ with $100$ independent replicates for every $(D,N)$ combination; each sample was evaluated by the four mappings (Morton, Hilbert, Aggressive Morton, Aggressive Hilbert). This gives $6\cdot3\cdot7\cdot4\cdot100=50{,}400$ indicator records.

Common random numbers were used to obtain paired comparisons. For each $(D,N)$ and replicate, a single matrix $U\sim U([0,1]^{N\times D})$ was generated and transformed coordinate-wise as $X_\alpha=I^{-1}_{\alpha,\alpha}(U)$, where $I^{-1}_{\alpha,\alpha}$ is the inverse regularized incomplete Beta function. Hence $X_1=U$ exactly and every nonuniform case is paired with the same uniform realisation. This pairing substantially reduces Monte Carlo noise in the quantities used to test H1--H3.

For the aggressive variants, $k=2$ and the fixed projection $\proj=(1,2)$ were used. Because the sampling model in \cref{eq:beta} is iid and exchangeable over coordinates, all coordinate pairs have the same population distribution; a single pair is therefore sufficient for this isotropic first study. The aggressive depth was chosen to match the number of projected strata to the sample size, $2^{kL_p}=N$, which gives settings: $N\in\{64,256,1024\}$ with corresponding prefix depths $L_p\in\{3,4,5\}$, respectively, such that $2^{kL_p}=N$ in each case.

The full-grid resolution $L$ was held fixed for a given $D$ across all sample sizes. The implementation targeted approximately $2^{10}N_{\max}^2$ represented cells before enforcing $L\ge \max L_p$, with $N_{\max}=1024$. This produced $L=(15,10,6,5,5,5) \text{ for } D=(2,3,5,10,20,40)$. The larger-than-minimal values at high $D$ arise because the aggressive prefix requires $L\ge5$.

HV was computed exactly on the line front with reference point $(1,1)$, and IGD$^+$ was computed against the continuous line front using \cref{eq:igdgap}; no discretised reference set was required. In addition to raw indicators, the paired analysis used:
\begin{align*}
    \Delta HV_\alpha
      &=HV_{\alpha=1}-HV_\alpha,\\
    \Delta IGD^+_\alpha
      &=IGD^+_\alpha-IGD^+_{\alpha=1},
\end{align*}
and the relative quantities:
\begin{align*}
    R_{HV}(\alpha)
      &=\frac{\tfrac12-HV_\alpha}{\tfrac12-HV_1}-1,\\
    R_{IGD}(\alpha)
      &=\frac{IGD^+_\alpha}{IGD^+_1}-1.
\end{align*}
Both relative measures are zero for the paired uniform case and are positive when the nonuniform sample worsens the corresponding indicator. Reported uncertainty intervals are mean $\pm1.96$ standard errors over the 100 independent replicates. 

For a measure-preserving scalar map and iid uniform scalar samples, the spacings have a Dirichlet distribution. Combining the associated spacing moments with \cref{eq:hvgap,eq:igdgap} gives the useful analytical baselines:
\begin{align*}
    \mathbb{E}[HV]
       &=\frac12-\frac{1}{N+2}
        =\frac{N}{2(N+2)},\\
    \mathbb{E}[IGD^+]
       &=\frac{N+3}{2(N+1)(N+2)}.
\end{align*}

\subsection{Results}\label{sec:results}
\noindent\textbf{H1: response to controlled Beta bias.}
For both aggressive variants, the uniform case is consistently preferred. Across the $6$ dimensionalities, $3$ sample sizes, and $6$ nonuniform values of $\alpha$, there are $108$ paired comparisons per aggressive mapping. For both Aggressive Morton and Aggressive Hilbert, the 95\% interval for $\Delta HV_\alpha$ is strictly positive in all $108/108$ comparisons, and the corresponding interval for $\Delta IGD^+_\alpha$ is also strictly positive in all $108/108$ comparisons.

This response also varies in magnitude: for every one of the $18$ $(D,N)$ combinations and for both aggressive mappings, the mean deterioration increases monotonically along $0.75\rightarrow0.5\rightarrow0.25$ and on the boundary-biased side and along $1.5\rightarrow2\rightarrow4$ on the centre-biased side, for both HV and IGD$^+$. Thus, the aggressive benchmarks provide a \textit{systematic graded response} to the strength of the distributional bias.

\begin{figure}[t]
\centering
\begin{tikzpicture}
\begin{groupplot}[
  group style={group size=2 by 1,horizontal sep=1.45cm},
  width=0.47\textwidth,height=0.34\textwidth,
  xmode=log,log basis x=2,
  xtick={0.25,0.5,0.75,1,1.5,2,4},
  xticklabels={$0.25$,$0.5$,$0.75$,$1$,$1.5$,$2$,$4$},
  xlabel={$\alpha$},
  ymin=-0.08,
  grid=major,
  grid style={gray!18},
  tick label style={font=\scriptsize},
  label style={font=\small},
  title style={font=\small\bfseries},
  legend style={font=\scriptsize,draw=none,fill=none,at={(1.1,-0.30)},anchor=north,legend columns=4},
  error bars/y dir=both,error bars/y explicit
]
\nextgroupplot[
  title={HV deficit increase},
  ylabel={$R_{HV}$},
  ymax=7.35,
]
\addplot+[mark=o,solid,thick] table[x=alpha,y=Morton,y error=MortonErr] {figdata/beta_D40_N1024_hv.dat};
\addlegendentry{Morton}
\addplot+[mark=square*,dashed,thick] table[x=alpha,y=Hilbert,y error=HilbertErr] {figdata/beta_D40_N1024_hv.dat};
\addlegendentry{Hilbert}
\addplot+[mark=triangle*,solid,thick] table[x=alpha,y=AggMorton,y error=AggMortonErr] {figdata/beta_D40_N1024_hv.dat};
\addlegendentry{Agg. Morton}
\addplot+[mark=diamond*,dashed,thick] table[x=alpha,y=AggHilbert,y error=AggHilbertErr] {figdata/beta_D40_N1024_hv.dat};
\addlegendentry{Agg. Hilbert}
\addplot[black!45,densely dotted] coordinates {(0.25,0) (4,0)};

\nextgroupplot[
  title={IGD$^+$ increase},
  ylabel={$R_{IGD}$},
  ymax=8.5,
]
\addplot+[mark=o,solid,thick] table[x=alpha,y=Morton,y error=MortonErr] {figdata/beta_D40_N1024_igd.dat};
\addplot+[mark=square*,dashed,thick] table[x=alpha,y=Hilbert,y error=HilbertErr] {figdata/beta_D40_N1024_igd.dat};
\addplot+[mark=triangle*,solid,thick] table[x=alpha,y=AggMorton,y error=AggMortonErr] {figdata/beta_D40_N1024_igd.dat};
\addplot+[mark=diamond*,dashed,thick] table[x=alpha,y=AggHilbert,y error=AggHilbertErr] {figdata/beta_D40_N1024_igd.dat};
\addplot[black!45,densely dotted] coordinates {(0.25,0) (4,0)};
\end{groupplot}
\end{tikzpicture}
\vspace{-2mm}
\caption{Response to the symmetric Beta sweep for $D=40$ and $N=1024$. Points are replicate means, and error bars are $95\%$ intervals. The standard Morton/Hilbert responses are effectively zero at this dimension, whereas the aggressive variants retain a strong graded response on both sides of $\alpha=1$.}
\label{fig:betaresponse}
\end{figure}
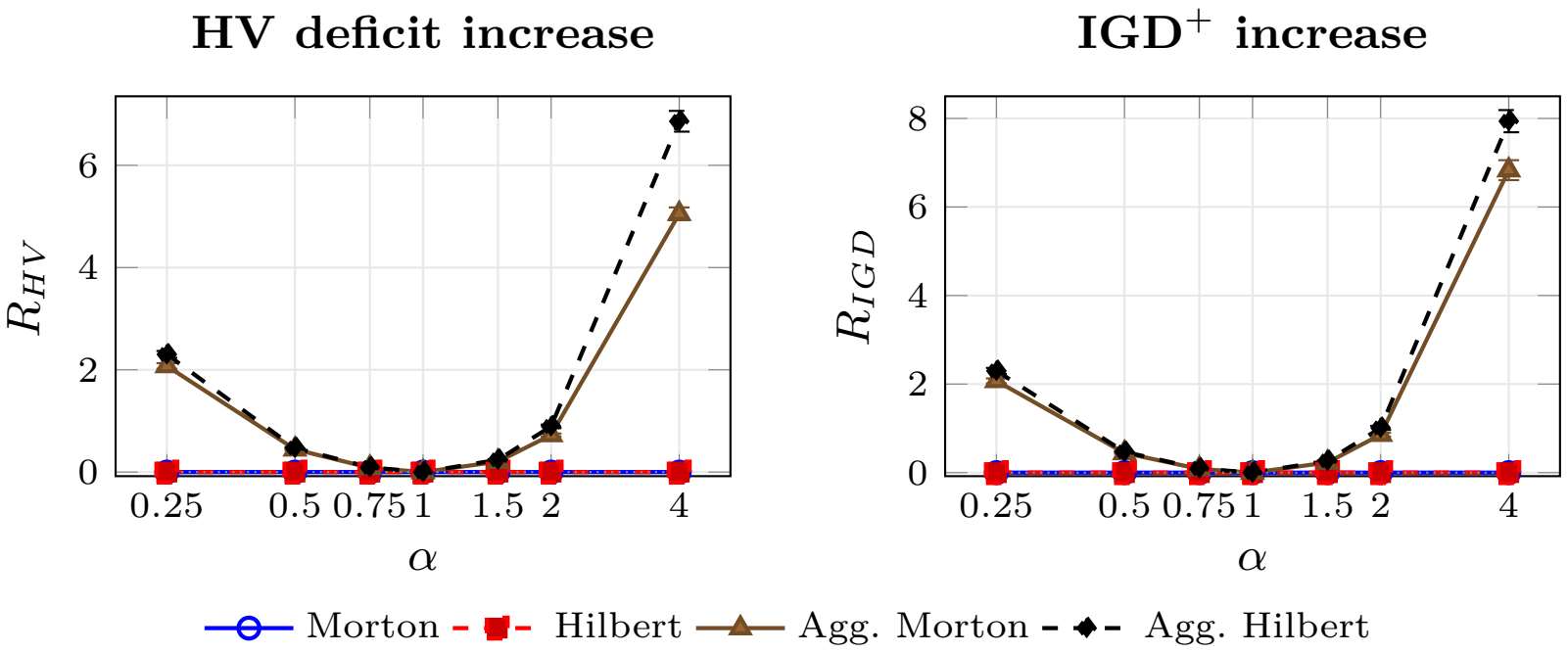

\Cref{fig:betaresponse} shows the most computationally demanding tested case. At $D=40$ and $N=1024$, the ordinary mappings are effectively flat over the complete Beta sweep. In contrast, the aggressive mappings \textit{successfully distinguish} even the mild cases $\alpha=0.75$ and $1.5$ and respond strongly to the extremes. For example, at $\alpha=0.5$, $R_{HV}$ is $0.445$ for Aggressive Morton and $0.471$ for Aggressive Hilbert; at $\alpha=2$ the corresponding values are $0.725$ and $0.894$. The same qualitative pattern appears for $R_{IGD}$.

\noindent\textbf{H2: dimensional attenuation of the standard mappings.}
The expected decrease in separation between $\alpha\ne1$ and $\alpha=1$ with increasing dimensionality is detectable for both RSFOs. \Cref{tab:significancecounts} reports, for each dimension, how many of the $18$ nonuniform $(N,\alpha)$ cases have a 95\% interval excluding zero in the expected direction. Both standard mappings detect all cases at $D=2$, but the number begins to decline by $D=5$ and collapses around $D=10$--$20$. At $D=20$ neither standard mapping detects any of the $18$ cases for either indicator. The isolated nonzero counts at $D=40$ are extremely small in magnitude and are not practically meaningful.
\begin{table}[t]
\centering
\caption{Number of nonuniform cases, out of 18 per dimension, whose paired 95\% interval excludes zero in the expected direction. Each entry is HV/IGD$^+$.}
\label{tab:significancecounts}
\begin{tabular}{rcccc}
\toprule
$D$ & Morton & Hilbert & Agg. Morton & Agg. Hilbert \\
\midrule
2  & 18/18 & 18/18 & 18/18 & 18/18 \\
3  & 18/17 & 18/18 & 18/18 & 18/18 \\
5  & 16/16 & 16/16 & 18/18 & 18/18 \\
10 &  8/7  & 10/9  & 18/18 & 18/18 \\
20 &  0/0  &  0/0  & 18/18 & 18/18 \\
40 &  3/1  &  0/1  & 18/18 & 18/18 \\
\bottomrule
\end{tabular}
\vspace{-3mm}
\end{table}
The symmetric Beta family also suggests a direct explanation for the observed transition. Symmetry implies $\Pr(X_j<1/2)=\Pr(X_j\ge1/2)=\frac12 \text{ for every }\alpha$.
Therefore, the first binary bit of every coordinate has exactly the same distribution for all $\alpha$. In Morton order, the first $D$ scalar bits are precisely these first-level coordinate bits; the Beta bias can only become visible after this initial block. With $N$ points, a characteristic resolvable front spacing is of order $1/N=2^{-\log_2N}$. Hence, once:
\begin{equation}
    D\gtrsim \log_2 N,
    \label{eq:attenuationthreshold}
\end{equation}
the first Beta-informative Morton bits occur at a scale finer than the typical $N$-point front spacing. The tested sample sizes have $\log_2N\in\{6,8,10\}$, which closely matches the empirical collapse near $D=10$. The Hilbert transform changes the exact bit sequence, so \cref{eq:attenuationthreshold} is not an exact Hilbert derivation, but the empirical Hilbert attenuation follows the same scale.

\begin{figure}[t]
\centering
\begin{tikzpicture}
\begin{groupplot}[
  group style={group size=2 by 2,horizontal sep=1.25cm,vertical sep=1.15cm},
  width=0.47\textwidth,height=0.29\textwidth,
  xmode=log,log basis x=2,
  xtick={2,3,5,10,20,40},
  xticklabels={$2$,$3$,$5$,$10$,$20$,$40$},
  xlabel={$D$},
  grid=major,
  grid style={gray!18},
  tick label style={font=\small},
  label style={font=\small},
  title style={font=\small\bfseries},
  error bars/y dir=both,error bars/y explicit
]
\nextgroupplot[
  title={$\alpha=0.5$},ylabel={$R_{HV}$},ymin=-0.035,ymax=0.64,
  legend to name=attlegend,
  legend style={font=\scriptsize,draw=none,fill=none,legend columns=4}
]
\addplot+[mark=o,solid,thick] table[x=D,y=Morton,y error=MortonErr] {figdata/atten_hv_a0p5.dat};\addlegendentry{Morton}
\addplot+[mark=square*,dashed,thick] table[x=D,y=Hilbert,y error=HilbertErr] {figdata/atten_hv_a0p5.dat};\addlegendentry{Hilbert}
\addplot+[mark=triangle*,solid,thick] table[x=D,y=AggMorton,y error=AggMortonErr] {figdata/atten_hv_a0p5.dat};\addlegendentry{Aggressive Morton}
\addplot+[mark=diamond*,dashed,thick] table[x=D,y=AggHilbert,y error=AggHilbertErr] {figdata/atten_hv_a0p5.dat};\addlegendentry{Aggressive Hilbert}
\addplot[black!45,densely dotted] coordinates {(2,0) (40,0)};

\nextgroupplot[title={$\alpha=2$},ylabel={$R_{HV}$},ymin=-0.05,ymax=1.08]
\addplot+[mark=o,solid,thick] table[x=D,y=Morton,y error=MortonErr] {figdata/atten_hv_a2p0.dat};
\addplot+[mark=square*,dashed,thick] table[x=D,y=Hilbert,y error=HilbertErr] {figdata/atten_hv_a2p0.dat};
\addplot+[mark=triangle*,solid,thick] table[x=D,y=AggMorton,y error=AggMortonErr] {figdata/atten_hv_a2p0.dat};
\addplot+[mark=diamond*,dashed,thick] table[x=D,y=AggHilbert,y error=AggHilbertErr] {figdata/atten_hv_a2p0.dat};
\addplot[black!45,densely dotted] coordinates {(2,0) (40,0)};

\nextgroupplot[ylabel={$R_{IGD}$},ymin=-0.035,ymax=0.64]
\addplot+[mark=o,solid,thick] table[x=D,y=Morton,y error=MortonErr] {figdata/atten_igd_a0p5.dat};
\addplot+[mark=square*,dashed,thick] table[x=D,y=Hilbert,y error=HilbertErr] {figdata/atten_igd_a0p5.dat};
\addplot+[mark=triangle*,solid,thick] table[x=D,y=AggMorton,y error=AggMortonErr] {figdata/atten_igd_a0p5.dat};
\addplot+[mark=diamond*,dashed,thick] table[x=D,y=AggHilbert,y error=AggHilbertErr] {figdata/atten_igd_a0p5.dat};
\addplot[black!45,densely dotted] coordinates {(2,0) (40,0)};

\nextgroupplot[ylabel={$R_{IGD}$},ymin=-0.05,ymax=1.18]
\addplot+[mark=o,solid,thick] table[x=D,y=Morton,y error=MortonErr] {figdata/atten_igd_a2p0.dat};
\addplot+[mark=square*,dashed,thick] table[x=D,y=Hilbert,y error=HilbertErr] {figdata/atten_igd_a2p0.dat};
\addplot+[mark=triangle*,solid,thick] table[x=D,y=AggMorton,y error=AggMortonErr] {figdata/atten_igd_a2p0.dat};
\addplot+[mark=diamond*,dashed,thick] table[x=D,y=AggHilbert,y error=AggHilbertErr] {figdata/atten_igd_a2p0.dat};
\addplot[black!45,densely dotted] coordinates {(2,0) (40,0)};
\end{groupplot}

\node[anchor=north] at ([yshift=-1mm]current bounding box.south) {\ref{attlegend}};

\end{tikzpicture}
\vspace{-2mm}
\caption{Dimensional attenuation at $N=1024$. The top row shows relative HV-deficit increase and the bottom row relative IGD$^+$ increase. Standard mappings lose their Beta sensitivity as $D$ grows, whereas the fixed-$k=2$ projected mappings retain almost the same response through $D=40$.}
\label{fig:attenuation}
\end{figure}
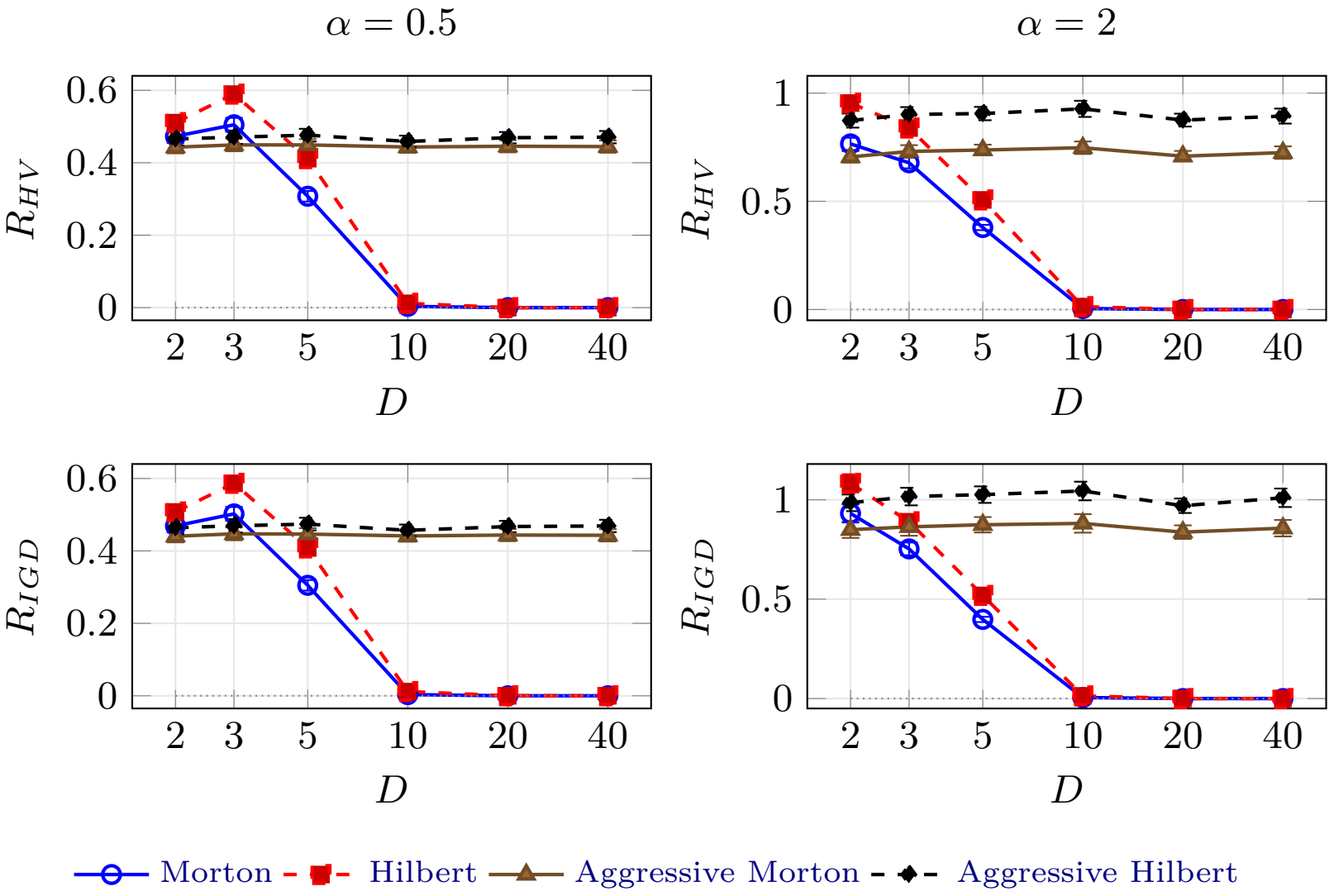
\noindent\textbf{H3: dimensionality-robust response of the aggressive variants.}
\Cref{fig:attenuation} shows the paired relative responses at $N=1024$ for representative boundary-biased ($\alpha=0.5$) and centre-biased ($\alpha=2$) cases. The standard variants fall to essentially zero by $D=20$. The aggressive curves, in contrast, are almost horizontal from $D=2$ to $D=40$.
For $\alpha=0.5$, Aggressive Morton changes from $R_{HV}=0.443$ at $D=2$ to $0.445$ at $D=40$, while Aggressive Hilbert changes from $0.466$ to $0.471$. For $R_{IGD}$, the corresponding changes are $0.441\rightarrow0.443$ and $0.464\rightarrow0.469$. For $\alpha=2$, the responses remain similarly stable: Aggressive Morton changes from $R_{HV}=0.705$ to $0.725$ and Aggressive Hilbert from $0.873$ to $0.894$. The $D=40$ response is therefore approximately $100$--$103\%$ of the $D=2$ response in these representative cases, rather than tending to zero.

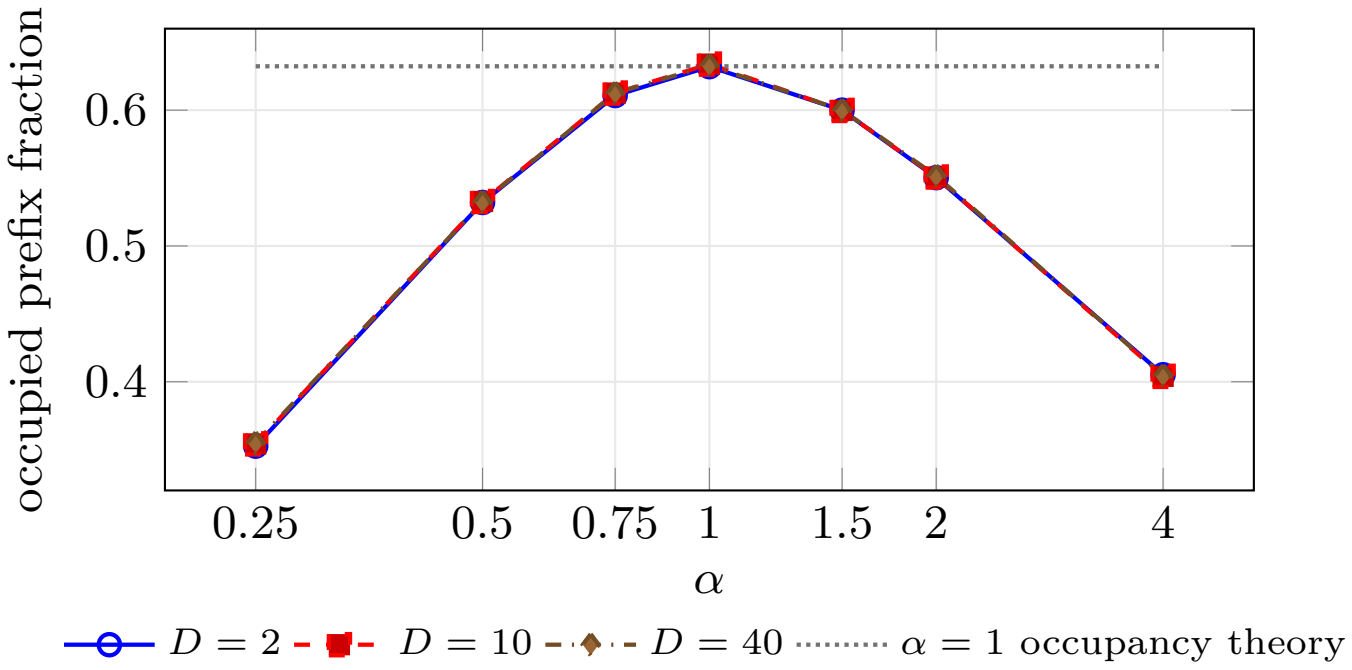
\begin{figure}[t]
\centering
\begin{tikzpicture}
\begin{axis}[
  width=0.72\textwidth,height=0.38\textwidth,
  xmode=log,log basis x=2,
  xtick={0.25,0.5,0.75,1,1.5,2,4},
  xticklabels={$0.25$,$0.5$,$0.75$,$1$,$1.5$,$2$,$4$},
  xlabel={$\alpha$},ylabel={occupied prefix fraction},
  ymin=0.32,ymax=0.66,
  grid=major,grid style={gray!18},
  legend style={font=\scriptsize,draw=none,fill=none,at={(0.5,-0.25)},anchor=north,legend columns=4},
]
\addplot+[mark=o,solid,thick] table[x=alpha,y=D2] {figdata/prefix_coverage_N1024.dat};\addlegendentry{$D=2$}
\addplot+[mark=square*,dashed,thick] table[x=alpha,y=D10] {figdata/prefix_coverage_N1024.dat};\addlegendentry{$D=10$}
\addplot+[mark=diamond*,dashdotted,thick] table[x=alpha,y=D40] {figdata/prefix_coverage_N1024.dat};\addlegendentry{$D=40$}
\addplot[black!55,densely dotted,thick] coordinates {(0.25,0.6323002606) (4,0.6323002606)};\addlegendentry{$\alpha=1$ occupancy theory}
\end{axis}
\end{tikzpicture}
\vspace{-2mm}
\caption{Occupied aggressive projected fraction for $N=1024$. Only $D=2,10,40$ are shown because all tested dimensions nearly overlap. The dotted line is the theoretical uniform occupancy $1-(1-1/N)^N=0.6323$.}
\label{fig:prefixcoverage}
\end{figure}
The mechanism is also visible directly in prefix occupancy. \Cref{fig:prefixcoverage} shows the fraction of the $N=1024$ prefix cells occupied by the sample. The curves for $D\in\{2,10,40\}$ are almost indistinguishable, as expected because the prefix uses only $k=2$ iid coordinates. Mean occupancy is maximal near the uniform case and decreases systematically under both boundary and centre concentration. Averaged over dimensions, the observed occupancies for $\alpha=(0.25,0.5,0.75,1,1.5,2,4)$ are approximately $(0.354,0.532,0.612,0.632,0.600,0.551,0.405)$. The aggressive variant promotes these dimensionally-stable occupancy differences into its most significant scalar intervals, explaining why the indicator response remains visible at large $D$.

\section{Conclusions}
This work investigated whether specially constructed test functions for multiobjective structural bias can retain a structured relation between decision and objective space while still making nonuniform decision-space coverage visible through standard multiobjective performance indicators. We proposed bi-objective test functions based on fixed-depth Morton and Hilbert recursive space-filling orderings, together with aggressive projected variants designed to preserve sensitivity in higher dimensionality. 

The computational study with symmetric Beta sampling shows that nonuniform coverage can be transferred to HV and IGD$^+$ in a controlled manner. For the standard Morton and Hilbert mappings, this sensitivity decreases rapidly with dimension and is largely lost around $D=10$--$20$. In contrast, the projected variants retain a strong and graded response up to $D=40$, with the observed prefix occupancy supporting the intended mechanism. The accompanying finite-grid diagnostics indicate that this attenuation is not explained by numerical collisions.

The present experiments validate the indicator sensitivity of the proposed construction, but not yet its effect on the search behaviour of an optimisation algorithm. A natural next step is therefore to embed the functions into actual multiobjective optimisation runs and study whether the different locality properties of Hilbert, Morton, and projected orderings lead to measurable differences in convergence and decision-space coverage, and establish the connection between the performance of the algorithms on these problems and structural bias.

\vspace{1mm}
{\footnotesize
\noindent\textbf{Supplementary material} is available at:
\url{https://zenodo.org/records/25227941}}

\bibliographystyle{splncs04}
\bibliography{references}

\appendix
\setlength{\floatsep}{5pt}
\setlength{\textfloatsep}{5pt}
\setlength{\intextsep}{5pt}

\end{document}